\documentclass[conference,9pt]{IEEEtran}

\usepackage{booktabs,tabularx}
\usepackage{cite}
\usepackage{amsmath,amssymb}
\usepackage{graphicx}
\usepackage{textcomp}
\usepackage{url}

\usepackage[table]{xcolor}
\usepackage{multirow}
\newcommand{\suf}[1]{\cellcolor{green!12}$#1$}
\newcommand{\trans}[1]{\cellcolor{yellow!20}$#1$}
\newcommand{\insuf}[1]{\cellcolor{red!12}$#1$}

\definecolor{sufficient}{RGB}{220,239,220}
\definecolor{transition}{RGB}{255,240,194}
\definecolor{insufficient}{RGB}{244,218,218}
\definecolor{unsupported}{RGB}{222,222,222}
\newcommand{\regS}{\cellcolor{sufficient}{\footnotesize\textbf{S}}}
\newcommand{\regT}{\cellcolor{transition}{\footnotesize\textbf{T}}}
\newcommand{\regI}{\cellcolor{insufficient}{\footnotesize\textbf{I}}}
\newcommand{\regNA}{\cellcolor{unsupported}{\footnotesize N/A}}

\title{\huge Mapping the Limits of Sensor-Based Human Activity Recognition\vspace{-0.2em}}

\author{
    Elian Riveros\\[0.3em]
    Institute of Computing\\
    University of Campinas (UNICAMP),
    Campinas, Brazil\\[0.3em]
    \texttt{eriveros@recod.unicamp.br}
}

\begin{document}

\maketitle

\begin{abstract}
How much can wearable sensor data be degraded before human activity recognition (HAR) performance declines? We map a multidimensional sufficiency frontier by varying sensor channels and body locations, sampling rate, spectral content, window length, and signal quality, both individually and in combination. We evaluate DLA, MHealth, and PAMAP2 using leave-one-subject-out validation and three complementary diagnostic probes: logistic regression, an RBF-kernel support vector machine, and MiniRocket. We classify each condition using a paired 95\% bootstrap confidence interval for balanced accuracy loss and a sufficiency margin of 2 percentage points. Applied individually, low-pass filtering at 6.25~Hz and 5\% packet loss met the sufficiency criterion across all datasets and probes. Three exploratory profiles combining mild degradations were sufficient in 25 of 27 dataset--probe comparisons. The most restrictive profile sufficient across all three probes was Mild-3 for DLA and PAMAP2 and Mild-1 for MHealth. These results show that the extent to which sensing can be reduced depends on the dataset, the degradation, and the diagnostic probe.
\end{abstract}

\section{Introduction}

Human Activity Recognition (HAR) relies on measurements captured by sensors placed at different body locations to distinguish human activities \cite{song2024deep}. Previous work has shown that sensor configurations and sampling rates can be reduced while preserving HAR performance
\cite{liu2025coss}. Performance limitations in these datasets, however, may arise for fundamentally different reasons. A dataset may lack sufficient discriminative \textit{information}; the information may still be present but poorly exposed by a given \textit{representation}; or an adequate representation may exist while a learning algorithm is unable to reliably \textit{estimate} the required decision function from the available observations. We investigate these three sources of limitation through a \textit{multidimensional sufficiency frontier}. Rather than directly searching for the best classifier or the smallest hardware configuration, we progressively transform the recorded sensor values and observe when activity discrimination moves from a sufficient regime toward transition and eventual failure. The central question is therefore: \textit{What limits HAR performance as sensor data are progressively degraded: information, representation, or estimation?} To approach this question, we intervene systematically on spatial, temporal, spectral, contextual, and signal-quality dimensions. Agreement or disagreement across complementary learning probes is then used to diagnose the nature of the observed limitation. This work reports the current stage of an ongoing study using three wearable HAR datasets.

\section{Methodology}

We evaluated \textbf{Daily Living Activities~(DLA)} (seven activities, six participants, 100~Hz, wrist inertial sensors), \textbf{MHealth} (12 activities, ten participants, 50~Hz, multiple body locations), and \textbf{PAMAP2} (eight evaluated activities, eight participants, 100~Hz, inertial sensors at the hand, chest, and ankle). We used multiclass leave-one-subject-out (LOSO) evaluation and report mean balanced accuracy across held-out participants. Table~\ref{tab:preliminary_results} gives the reference scores for each dataset and probe.

\begin{figure*}[!t]
    \centering
    \includegraphics[width=\textwidth]{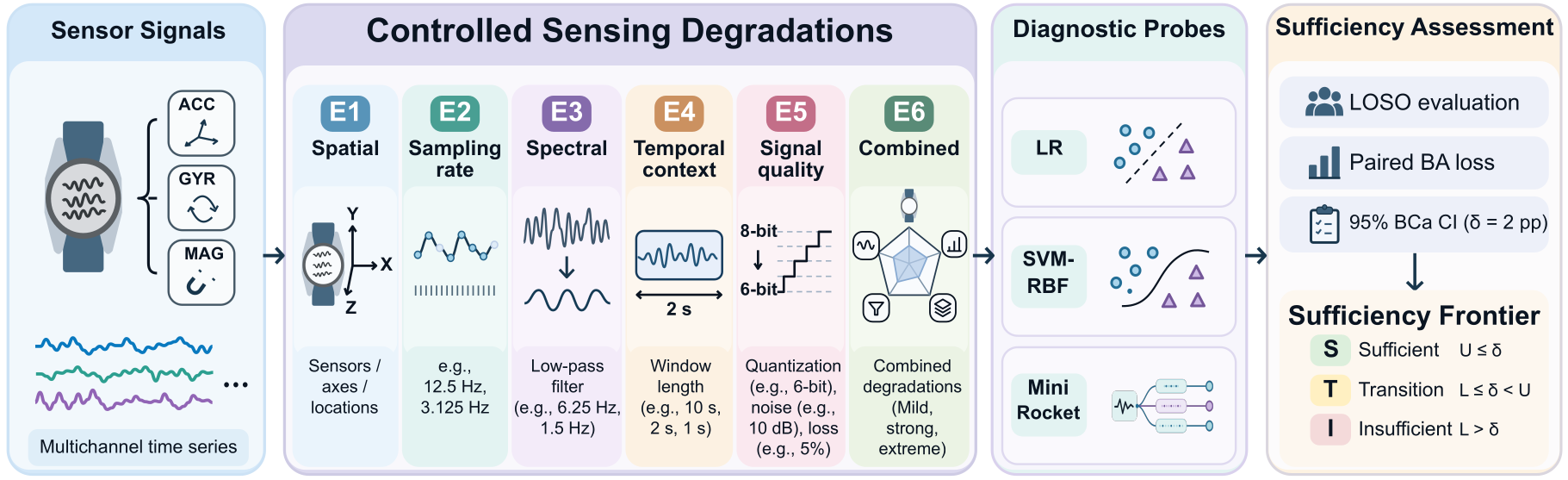}
    \caption{Experimental pipeline for assessing sensing sufficiency.
    E1--E5 vary one sensing dimension at a time, and E6 combines
    degradations in six dataset-specific profiles. For each diagnostic
    probe, the sufficiency regime is determined from the lower ($L$)
    and upper ($U$) bounds of the 95\% BCa confidence interval for the
    paired balanced accuracy loss relative to the corresponding
    reference, using a margin of $\delta=2$ percentage points.}
    \label{fig:har_pipeline}
\end{figure*}

Figure~\ref{fig:har_pipeline} summarizes the experimental workflow
from controlled sensing degradations to sufficiency assessment
under leave-one-subject-out (LOSO) evaluation.

Figure~\ref{fig:har_pipeline} summarizes the experimental workflow, from controlled degradation of multichannel sensor signals to the assessment of sensing sufficiency under LOSO evaluation.

LR, SVM-RBF, and MiniRocket \cite{dempster2021minirocket} were used as complementary \textit{diagnostic probes}, rather than competing classifiers. LR and SVM share handcrafted statistical and spectral features but provide linear and nonlinear decision functions, respectively, while MiniRocket provides an alternative representation directly from the raw time series. Their agreement or disagreement helps distinguish limitations associated with the data representation from those associated with the learner.

For MiniRocket, we averaged paired differences across five seeds within each participant. LR and SVM-RBF used one seed each. We then resampled participants to estimate uncertainty.

Six experiments progressively remove or degrade information: \textbf{E1} channels, sensors, and body locations; \textbf{E2} sampling rate; \textbf{E3} spectral content; \textbf{E4} temporal context; \textbf{E5} quantization, noise, and packet loss; and \textbf{E6} combinations of these degradations to identify multidimensional frontiers.

E6 evaluates six dataset-specific profiles (Mild-1, Mild-2, Mild-3, Conservative, Strong/aggressive, and Extreme). The three exploratory mild profiles were specified before training based on previous single-dimension results. Table~\ref{tab:e6_profiles} lists the signal settings for each profile. E6 uses centered windows within complete 10-s horizons. Its reference uses the full input at the native sampling rate for the entire 10-s horizon. The mild-profile contrasts match the reference by participant, model seed, and scored horizon.


\subsection{Sufficiency Criterion}

For each diagnostic probe, performance loss is defined as
the difference in balanced accuracy between the reference
and degraded conditions:

\begin{equation}
\Delta = BA_{\mathrm{ref}} - BA_{\mathrm{deg}}.
\end{equation}

Uncertainty is estimated through paired 95\% BCa bootstrap
confidence intervals across LOSO participants.
Let $[L,U]$ denote the confidence interval of $\Delta$
and $\delta=2$ percentage points the sufficiency margin.

Conditions are classified into three empirical regimes:

\begin{equation}
R(\Delta)=
\begin{cases}
\text{Sufficient}, & U \leq \delta,\\
\text{Transition}, & L \leq \delta < U,\\
\text{Insufficient}, & L > \delta.
\end{cases}
\end{equation}

The transition regime indicates statistical uncertainty
regarding sufficiency. These regimes characterize empirical
performance boundaries under the evaluated diagnostic
probes rather than intrinsic limits of the available
sensor information.

\section{Preliminary Results}

Table~\ref{tab:preliminary_results} summarizes the effects of
progressive sensor information degradation across the three
datasets and diagnostic probes. The results reveal substantial
redundancy in several sensing dimensions, although sensitivity
to degradation varies across datasets and learning probes.

In \textbf{E1}, removing the magnetometer preserved or improved recognition performance in DLA and PAMAP2, whereas restricting sensing to a single body location reduced performance in MHealth and PAMAP2. In \textbf{E2}, reducing the sampling rate to 12.5 and 3.125Hz resulted in smaller performance losses for LR and SVM-RBF than for MiniRocket across all three datasets, with the most pronounced differences observed in DLA. In \textbf{E3}, low-pass filtering at 6.25~Hz preserved high balanced accuracy across all three
datasets, indicating that substantial discriminative information is retained at lower frequencies.

\begin{figure}[!t]
    \centering
    \includegraphics[width=\columnwidth]
    {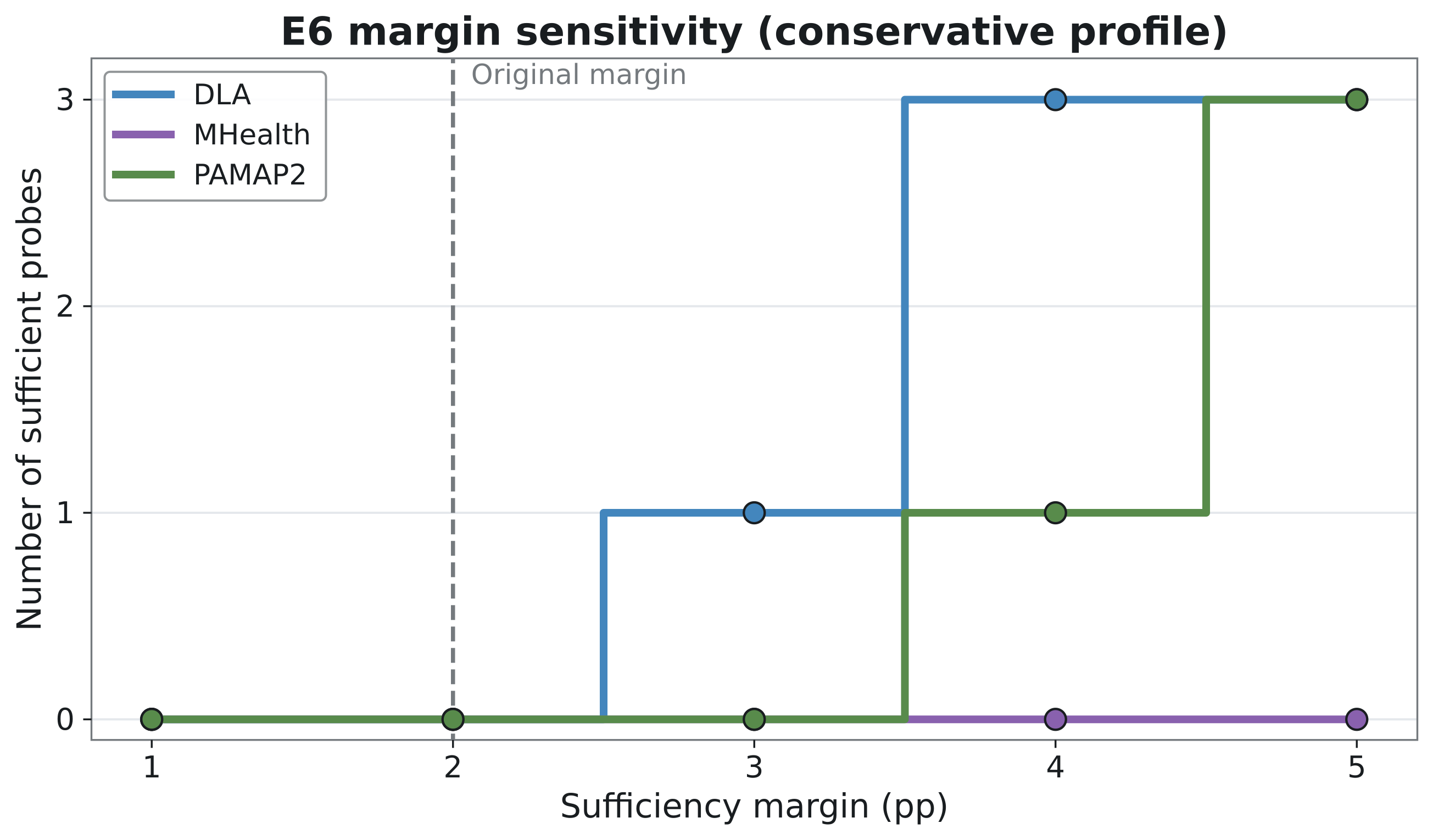}
    \caption{Number of probes classified as sufficient for the E6
    Conservative profile at margins from 1 to 5 pp. The vertical
    dashed line marks the main 2-pp margin.}
    \label{fig:e6_margin_sensitivity}
\end{figure}

In \textbf{E4}, reducing temporal context affected the datasets
differently. MHealth remained relatively stable with 2-s windows,
whereas DLA and PAMAP2 exhibited more pronounced performance
losses. In \textbf{E5}, quantization, additive noise, and packet loss
generally produced limited changes in mean balanced accuracy
when applied individually.

In \textbf{E6}, the three exploratory mild profiles met the
2-pp sufficiency criterion in 25 of 27 dataset--probe comparisons
against the full-input 10-s reference. Mild-1 was sufficient for all
three probes in every dataset. Mild-2 and Mild-3 were sufficient in
eight of nine comparisons each. The two transitions occurred for
SVM-RBF in MHealth, where the upper 95\% BCa bound was 2.08~pp
for both profiles. Conservative was in transition for every probe in
DLA and PAMAP2 and insufficient for every probe in MHealth. Strong
was insufficient in all nine comparisons. Extreme was insufficient
for LR and SVM-RBF in all datasets, and its input sequences were
shorter than the minimum length supported by MiniRocket.

Table~\ref{tab:paired_loss} reports the paired BA losses and 95\%
BCa confidence intervals. Table~\ref{tab:sufficiency_frontier} shows
the corresponding sufficiency regimes. Low-pass filtering at 6.25~Hz
and 5\% packet loss were sufficient across all datasets and probes when
applied individually. Sampling-rate reductions produced disagreement
among probes, while the temporal-context reductions yielded agreement
among probes within each dataset. E6 shows that some combinations of
reductions preserve performance within the prespecified margin and
that the most restrictive sufficient combination varies by dataset.

\section{Discussion and Future Work}

The frontiers characterize empirical performance boundaries under the
evaluated probes. Agreement and disagreement motivate three diagnostic
hypotheses. An \textit{information limit} arises when the remaining
signal may carry insufficient discriminative information. A
\textit{representation limit} arises when a probe may fail to capture
the information available in the signal. An \textit{estimation limit}
arises when the learner may be unable to estimate the decision function
reliably. Several of these mechanisms may contribute to the same
observed loss.

Among the evaluated E6 profiles, the most restrictive profile sufficient
across all three probes was Mild-3 for DLA and PAMAP2 and Mild-1 for
MHealth. The mild-profile design drew on earlier results from these same
participants, so the profile selection remains exploratory. The
intervals describe individual contrasts.

Figure~\ref{fig:e6_margin_sensitivity} shows that at 2~pp none of the
Conservative comparisons met the sufficiency criterion. On the tested
margin grid, all three probes first met the criterion at 4~pp for DLA
and 5~pp for PAMAP2. No MHealth probe met the criterion at margins
from 1 to 5~pp. Mild-1 met the criterion across all datasets and
probes at the main 2-pp margin.

We will extend the protocol to additional HAR datasets and complement
the classifiers with model-free separability measures. After fixing the
frontier definition, we will evaluate a confirmatory learner with a
different inductive bias. We will also evaluate how sufficient sensing
configurations translate into reductions in acquisition, memory,
communication, computation, latency, and energy.

\bibliographystyle{IEEEtran}
\bibliography{references}


\clearpage
\onecolumn
\thispagestyle{empty}

\vspace*{\fill}
\begin{center}
    {\Huge\bfseries Appendices}
\end{center}
\vspace*{\fill}

\clearpage

\begin{table}[!htbp]
\centering
\small
\setlength{\tabcolsep}{3pt}
\caption{Mean multiclass balanced accuracy and standard deviation
across LOSO participants (\%). MiniRocket scores are averaged
across five seeds within each participant before computing
participant-level statistics.}
\label{tab:preliminary_results}
\resizebox{\textwidth}{!}{%
\begin{tabular}{@{}llrrrrrrrrr@{}}
\toprule
& & \multicolumn{3}{c}{DLA}
  & \multicolumn{3}{c}{MHealth}
  & \multicolumn{3}{c}{PAMAP2} \\
\cmidrule(lr){3-5}
\cmidrule(lr){6-8}
\cmidrule(lr){9-11}
Exp. & Condition
& LR & SVM-RBF & MR
& LR & SVM-RBF & MR
& LR & SVM-RBF & MR \\
\midrule

E0 & Full configuration
& $92.24\pm3.37$ & $91.19\pm4.52$ & $95.85\pm2.95$
& $97.50\pm3.06$ & $97.08\pm3.10$ & $96.17\pm3.98$
& $91.66\pm8.46$ & $92.21\pm5.71$ & $93.30\pm8.61$ \\

\midrule

E1 & Without magnetometer
& $93.83\pm4.04$ & $93.75\pm3.35$ & $96.61\pm2.89$
& -- & -- & --
& $94.04\pm4.34$ & $93.95\pm3.94$ & $94.60\pm4.02$ \\

& Single sensor location
& $92.24\pm3.37$ & $91.19\pm4.52$ & $95.85\pm2.95$
& $86.97\pm9.39$ & $86.61\pm9.12$ & $89.32\pm8.09$
& $84.93\pm11.57$ & $83.95\pm11.97$ & $86.04\pm9.80$ \\

\midrule

E2 & Native rate
& $92.24\pm3.37$ & $91.19\pm4.52$ & $95.85\pm2.95$
& $97.50\pm3.06$ & $97.08\pm3.10$ & $96.17\pm3.98$
& $91.66\pm8.46$ & $92.21\pm5.71$ & $93.30\pm8.61$ \\

& 12.5\,Hz
& $92.90\pm3.41$ & $91.71\pm4.63$ & $94.08\pm3.72$
& $98.61\pm2.70$ & $98.33\pm2.91$ & $95.75\pm4.33$
& $92.17\pm8.07$ & $93.28\pm4.44$ & $91.65\pm8.54$ \\

& 3.125\,Hz
& $90.96\pm3.88$ & $90.06\pm5.64$ & $88.16\pm5.03$
& $97.78\pm2.94$ & $97.22\pm3.65$ & $94.31\pm3.60$
& $92.81\pm8.33$ & $92.77\pm6.54$ & $90.78\pm7.16$ \\

\midrule

E3 & Low-pass at 6.25\,Hz
& $92.96\pm3.17$ & $91.79\pm5.49$ & $94.87\pm3.24$
& $97.50\pm3.06$ & $97.92\pm3.09$ & $97.42\pm3.02$
& $92.55\pm7.88$ & $92.68\pm5.31$ & $92.84\pm8.77$ \\

& Low-pass at 1.5\,Hz
& $91.10\pm4.10$ & $90.88\pm5.48$ & $93.38\pm4.51$
& $97.08\pm3.95$ & $96.61\pm3.52$ & $96.70\pm3.88$
& $92.09\pm7.26$ & $92.38\pm6.48$ & $93.80\pm7.70$ \\

\midrule

E4 & 10\,s windows
& $93.10\pm2.90$ & $91.97\pm4.50$ & $95.38\pm2.46$
& $96.39\pm3.83$ & $97.22\pm3.70$ & $97.03\pm3.07$
& $93.64\pm5.58$ & $93.82\pm4.95$ & $94.11\pm6.50$ \\

& 5\,s windows (ref.)
& $90.01\pm4.01$ & $89.39\pm3.64$ & $93.14\pm3.16$
& $96.39\pm3.54$ & $96.25\pm3.07$ & $96.44\pm3.67$
& $90.69\pm6.53$ & $90.79\pm6.42$ & $92.70\pm7.44$ \\

& 2\,s windows
& $82.35\pm4.75$ & $84.90\pm5.42$ & $87.87\pm4.42$
& $96.25\pm4.14$ & $96.67\pm2.79$ & $96.31\pm3.44$
& $87.54\pm7.80$ & $87.49\pm6.70$ & $89.91\pm7.80$ \\

& 1\,s windows
& $75.67\pm6.04$ & $80.20\pm5.31$ & $82.58\pm4.72$
& $94.94\pm4.53$ & $94.97\pm4.20$ & $93.97\pm3.03$
& $86.18\pm7.36$ & $85.49\pm7.49$ & $87.17\pm7.10$ \\

\midrule

E5 & 6-bit quantization
& $91.82\pm4.62$ & $89.92\pm5.73$ & $95.90\pm4.61$
& $97.50\pm3.06$ & $97.22\pm3.00$ & $96.31\pm3.79$
& $91.83\pm8.97$ & $91.42\pm7.42$ & $93.44\pm8.76$ \\

& 10\,dB SNR
& $93.45\pm3.89$ & $91.13\pm5.49$ & $96.18\pm2.33$
& $95.69\pm4.46$ & $97.08\pm3.37$ & $96.50\pm3.66$
& $95.33\pm8.68$ & $94.67\pm9.48$ & $92.33\pm13.28$ \\

& 5\% packet loss
& $92.12\pm3.18$ & $91.21\pm4.63$ & $95.80\pm2.98$
& $97.08\pm3.10$ & $97.22\pm3.00$ & $96.64\pm3.61$
& $91.68\pm8.26$ & $92.16\pm5.48$ & $93.57\pm8.34$ \\

\midrule

E6 & Mild-1
& $94.07\pm2.57$ & $92.33\pm5.12$ & $95.29\pm2.68$
& $97.08\pm3.49$ & $97.50\pm3.26$ & $97.19\pm2.64$
& $93.11\pm6.04$ & $94.41\pm4.50$ & $94.00\pm6.77$ \\

& Mild-2
& $94.32\pm3.33$ & $94.73\pm3.29$ & $96.70\pm2.42$
& $97.36\pm3.17$ & $97.22\pm3.40$ & $97.64\pm2.67$
& $94.87\pm3.67$ & $95.54\pm3.55$ & $95.51\pm3.01$ \\

& Mild-3
& $95.04\pm3.21$ & $94.55\pm3.45$ & $96.33\pm2.68$
& $97.22\pm3.53$ & $97.36\pm3.73$ & $97.28\pm2.79$
& $95.41\pm2.69$ & $95.98\pm2.07$ & $95.54\pm3.02$ \\

& Conservative
& $90.66\pm3.04$ & $92.22\pm3.31$ & $93.53\pm3.51$
& $82.35\pm9.83$ & $84.56\pm9.53$ & $88.98\pm7.61$
& $90.90\pm3.73$ & $92.10\pm3.22$ & $91.25\pm3.89$ \\

& Strong/aggressive
& $81.26\pm6.21$ & $83.51\pm5.44$ & $81.06\pm4.18$
& $81.14\pm6.67$ & $78.64\pm9.68$ & $84.57\pm6.71$
& $85.87\pm6.87$ & $86.87\pm5.61$ & $84.93\pm4.78$ \\

& Extreme
& $66.19\pm5.13$ & $69.59\pm5.48$ & N/A
& $53.69\pm7.48$ & $51.75\pm6.68$ & N/A
& $63.67\pm6.97$ & $63.33\pm10.60$ & N/A \\

\bottomrule
\end{tabular}%
}

\par\smallskip
\begin{minipage}{\textwidth}
\footnotesize
MR denotes MiniRocket.
DLA, MHealth, and PAMAP2 comprise 6, 10, and 8
participants, respectively.
E0 provides the shared reference for E1, E2, E3,
and E5 at native rates of 100, 50, and 100\,Hz.
E4 uses centered windows within fixed 10-s horizons.
E6 uses the full-input 10-s condition shown in the E4 block
as its reference. Table~\ref{tab:e6_profiles} lists the
dataset-specific E6 profiles.
N/A indicates an unsupported MiniRocket input length.
Dashes indicate inapplicable conditions.
\end{minipage}
\end{table}

\begin{table}[!htbp]
\centering
\scriptsize
\setlength{\tabcolsep}{4pt}
\caption{Paired balanced accuracy loss (percentage points)
and 95\% BCa confidence intervals across LOSO participants.
Green, yellow, and red indicate sufficient, transition,
and insufficient regimes, respectively, under a
2-percentage-point sufficiency margin.}
\label{tab:paired_loss}
\begin{tabular*}{\textwidth}{@{\extracolsep{\fill}}lllrrr@{}}
\toprule
Exp. & Condition & Probe & DLA & MHealth & PAMAP2 \\
\midrule

\multirow{6}{*}{E1}
& \multirow{3}{*}{Without magnetometer}
& LR
& \suf{-1.59\,[-4.45,0.39]}
& --
& \suf{-2.38\,[-9.16,-0.08]} \\

& & SVM-RBF
& \suf{-2.57\,[-7.07,-0.66]}
& --
& \suf{-1.74\,[-6.38,0.01]} \\

& & MR
& \suf{-0.76\,[-1.95,-0.07]}
& --
& \suf{-1.29\,[-6.78,0.63]} \\

\cmidrule(lr){2-6}

& \multirow{3}{*}{Single sensor location}
& LR
& --
& \insuf{10.53\,[6.57,15.19]}
& \insuf{6.73\,[2.69,12.92]} \\

& & SVM-RBF
& --
& \insuf{10.47\,[6.50,14.28]}
& \insuf{8.26\,[4.37,14.33]} \\

& & MR
& --
& \insuf{6.85\,[2.96,11.29]}
& \insuf{7.26\,[4.76,13.47]} \\

\midrule

\multirow{6}{*}{E2}
& \multirow{3}{*}{12.5\,Hz}
& LR
& \suf{-0.66\,[-1.85,0.82]}
& \suf{-1.11\,[-3.52,-0.14]}
& \suf{-0.51\,[-4.13,1.11]} \\

& & SVM-RBF
& \suf{-0.52\,[-1.44,0.29]}
& \suf{-1.25\,[-2.92,-0.28]}
& \suf{-1.07\,[-4.07,0.26]} \\

& & MR
& \trans{1.77\,[0.85,2.64]}
& \suf{0.42\,[-0.06,1.20]}
& \trans{1.66\,[0.97,2.54]} \\

\cmidrule(lr){2-6}

& \multirow{3}{*}{3.125\,Hz}
& LR
& \trans{1.28\,[-0.50,2.27]}
& \suf{-0.28\,[-1.56,0.42]}
& \suf{-1.15\,[-3.89,0.53]} \\

& & SVM-RBF
& \trans{1.12\,[-0.51,2.34]}
& \trans{-0.14\,[-1.67,2.36]}
& \suf{-0.56\,[-2.58,1.85]} \\

& & MR
& \insuf{7.69\,[5.65,9.16]}
& \trans{1.86\,[0.89,3.10]}
& \trans{2.52\,[0.99,3.81]} \\

\midrule

\multirow{6}{*}{E3}
& \multirow{3}{*}{Low-pass at 6.25\,Hz}
& LR
& \suf{-0.71\,[-1.19,0.09]}
& \suf{0.00\,[-1.25,0.97]}
& \suf{-0.88\,[-3.49,0.29]} \\

& & SVM-RBF
& \suf{-0.60\,[-1.79,0.13]}
& \suf{-0.83\,[-2.22,0.28]}
& \suf{-0.47\,[-1.73,0.25]} \\

& & MR
& \suf{0.98\,[0.58,1.36]}
& \suf{-1.25\,[-2.62,-0.28]}
& \suf{0.46\,[0.11,1.09]} \\

\cmidrule(lr){2-6}

& \multirow{3}{*}{Low-pass at 1.5\,Hz}
& LR
& \trans{1.14\,[-0.58,2.99]}
& \suf{0.42\,[-0.56,1.67]}
& \suf{-0.43\,[-3.09,0.62]} \\

& & SVM-RBF
& \suf{0.31\,[-0.80,1.33]}
& \suf{0.47\,[-0.42,1.50]}
& \trans{-0.17\,[-1.58,2.01]} \\

& & MR
& \trans{2.47\,[1.36,4.09]}
& \suf{-0.53\,[-1.92,0.67]}
& \suf{-0.50\,[-2.61,0.65]} \\

\midrule

\multirow{9}{*}{E4}
& \multirow{3}{*}{10\,s windows}
& LR
& \suf{-3.09\,[-5.63,-1.14]}
& \suf{0.00\,[-1.82,1.67]}
& \suf{-2.95\,[-3.81,-2.19]} \\

& & SVM-RBF
& \suf{-2.57\,[-4.05,-1.03]}
& \suf{-0.97\,[-2.64,1.39]}
& \suf{-3.03\,[-4.84,-1.85]} \\

& & MR
& \suf{-2.24\,[-3.28,-1.22]}
& \suf{-0.58\,[-1.80,0.03]}
& \suf{-1.41\,[-2.75,-0.70]} \\

\cmidrule(lr){2-6}

& \multirow{3}{*}{2\,s windows}
& LR
& \insuf{7.66\,[6.42,10.10]}
& \suf{0.14\,[-0.69,1.53]}
& \trans{3.15\,[1.96,5.07]} \\

& & SVM-RBF
& \insuf{4.49\,[2.21,5.98]}
& \suf{-0.42\,[-0.97,0.14]}
& \trans{3.30\,[0.91,5.91]} \\

& & MR
& \insuf{5.27\,[4.40,6.44]}
& \suf{0.14\,[-0.67,1.00]}
& \trans{2.79\,[0.57,4.03]} \\

\cmidrule(lr){2-6}

& \multirow{3}{*}{1\,s windows}
& LR
& \insuf{14.33\,[11.91,17.04]}
& \trans{1.44\,[-0.14,2.86]}
& \insuf{4.51\,[2.98,6.25]} \\

& & SVM-RBF
& \insuf{9.20\,[7.67,10.76]}
& \trans{1.28\,[0.14,2.97]}
& \insuf{5.30\,[2.97,8.15]} \\

& & MR
& \insuf{10.56\,[9.55,12.40]}
& \trans{2.47\,[1.41,3.60]}
& \insuf{5.53\,[3.92,6.95]} \\

\midrule

\multirow{9}{*}{E5}
& \multirow{3}{*}{6-bit quantization}
& LR
& \suf{0.42\,[-0.60,1.65]}
& \suf{0.00\,[0.00,0.00]}
& \suf{-0.16\,[-1.14,0.46]} \\

& & SVM-RBF
& \trans{1.27\,[0.28,3.17]}
& \suf{-0.14\,[-0.69,0.00]}
& \trans{0.79\,[-0.71,2.33]} \\

& & MR
& \trans{-0.04\,[-0.87,2.11]}
& \suf{-0.14\,[-0.42,-0.06]}
& \trans{-0.14\,[-1.83,3.23]} \\

\cmidrule(lr){2-6}

& \multirow{3}{*}{10\,dB SNR}
& LR
& \suf{-1.21\,[-4.19,1.65]}
& \trans{1.81\,[0.42,5.14]}
& \suf{-3.66\,[-7.36,-1.80]} \\

& & SVM-RBF
& \suf{0.05\,[-1.78,1.78]}
& \suf{0.00\,[-0.97,1.39]}
& \trans{-2.46\,[-5.06,4.16]} \\

& & MR
& \suf{-0.33\,[-1.62,0.85]}
& \suf{-0.33\,[-2.61,1.61]}
& \trans{0.98\,[-1.90,5.58]} \\

\cmidrule(lr){2-6}

& \multirow{3}{*}{5\% packet loss}
& LR
& \suf{0.12\,[-0.20,0.38]}
& \suf{0.42\,[0.00,1.11]}
& \suf{-0.02\,[-0.30,0.11]} \\

& & SVM-RBF
& \suf{-0.02\,[-0.14,0.10]}
& \suf{-0.14\,[-0.69,0.00]}
& \suf{0.05\,[-0.40,0.43]} \\

& & MR
& \suf{0.06\,[-0.04,0.20]}
& \suf{-0.47\,[-1.18,-0.08]}
& \suf{-0.27\,[-0.68,-0.02]} \\

\midrule

\multirow{18}{*}{E6} & \multirow{3}{*}{Mild-1}
& LR
& \suf{-0.98\,[-1.85,-0.12]}
& \suf{-0.69\,[-2.08,0.83]}
& \suf{0.52\,[0.00,1.68]} \\

& & SVM-RBF
& \suf{-0.36\,[-1.59,0.12]}
& \suf{-0.28\,[-1.57,0.97]}
& \suf{-0.59\,[-1.53,-0.08]} \\

& & MR
& \suf{0.09\,[-0.12,0.33]}
& \suf{-0.17\,[-0.94,0.14]}
& \suf{0.11\,[-0.22,0.54]} \\

\cmidrule(lr){2-6}

 & \multirow{3}{*}{Mild-2}
& LR
& \suf{-1.23\,[-2.38,0.24]}
& \suf{-0.97\,[-2.92,0.69]}
& \suf{-1.23\,[-7.21,0.90]} \\

& & SVM-RBF
& \suf{-2.76\,[-7.17,-0.30]}
& \trans{0.00\,[-1.94,2.08]}
& \suf{-1.72\,[-6.66,0.11]} \\

& & MR
& \suf{-1.32\,[-2.37,-0.78]}
& \suf{-0.61\,[-2.36,0.11]}
& \suf{-1.40\,[-5.26,0.22]} \\

\cmidrule(lr){2-6}

 & \multirow{3}{*}{Mild-3}
& LR
& \suf{-1.94\,[-2.97,-0.64]}
& \suf{-0.83\,[-4.11,0.83]}
& \suf{-1.77\,[-6.81,0.24]} \\

& & SVM-RBF
& \suf{-2.58\,[-7.20,-0.22]}
& \trans{-0.14\,[-3.19,2.08]}
& \suf{-2.16\,[-6.82,-0.26]} \\

& & MR
& \suf{-0.95\,[-2.15,-0.23]}
& \suf{-0.25\,[-1.64,1.06]}
& \suf{-1.43\,[-5.55,0.26]} \\

\cmidrule(lr){2-6}

& \multirow{3}{*}{Conservative}
& LR
& \trans{2.44\,[1.07,3.83]}
& \insuf{14.04\,[9.69,19.94]}
& \trans{2.74\,[-2.31,4.64]} \\

& & SVM-RBF
& \trans{-0.25\,[-5.46,2.70]}
& \insuf{12.67\,[8.05,16.58]}
& \trans{1.72\,[-1.64,3.64]} \\

& & MR
& \trans{1.85\,[-0.78,3.23]}
& \insuf{8.04\,[4.94,11.83]}
& \trans{2.86\,[0.31,4.62]} \\

\cmidrule(lr){2-6}

& \multirow{3}{*}{Strong/aggressive}
& LR
& \insuf{11.83\,[9.25,14.90]}
& \insuf{15.25\,[10.81,19.03]}
& \insuf{7.77\,[5.16,10.80]} \\

& & SVM-RBF
& \insuf{8.46\,[2.56,12.04]}
& \insuf{18.58\,[13.02,24.86]}
& \insuf{6.95\,[4.81,10.74]} \\

& & MR
& \insuf{14.31\,[12.86,16.02]}
& \insuf{12.46\,[9.49,16.16]}
& \insuf{9.18\,[6.16,11.30]} \\

\cmidrule(lr){2-6}

& \multirow{3}{*}{Extreme}
& LR
& \insuf{26.91\,[24.80,32.41]}
& \insuf{42.69\,[38.94,46.51]}
& \insuf{29.97\,[24.57,33.70]} \\

& & SVM-RBF
& \insuf{22.38\,[20.74,23.60]}
& \insuf{45.47\,[41.97,49.92]}
& \insuf{30.49\,[25.45,37.62]} \\

& & MR
& N/A & N/A & N/A \\

\bottomrule
\end{tabular*}

\par\smallskip
\begin{minipage}{\textwidth}
\footnotesize
Loss is defined as reference minus condition balanced accuracy.
Differences are paired by participant and model seed.
MiniRocket averages five seed-level differences within
each participant; LR and SVM-RBF use one seed.
E1--E3 and E5 use E0 as their reference,
E4 uses 5-s centered windows, and E6 uses the
full-input 10-s configuration.
E2 decimation may alter evaluated horizons.
Noise and packet-loss realizations are fixed across seeds.
Intervals are pointwise.
N/A indicates unsupported input length.
\end{minipage}
\end{table}

\begin{table}[!htbp]
\centering
\fontsize{11}{12}\selectfont
\setlength{\tabcolsep}{3pt}
\renewcommand{\arraystretch}{1.15}
\caption{Empirical multidimensional sufficiency frontiers
across datasets and diagnostic probes. Regions are determined
from the paired 95\% BCa confidence intervals reported in
Table~\ref{tab:paired_loss}, using a sufficiency margin
of 2 percentage points.}
\label{tab:sufficiency_frontier}

\begin{tabular}{@{}llccccccccc@{}}
\toprule

& & \multicolumn{3}{c}{DLA}
  & \multicolumn{3}{c}{MHealth}
  & \multicolumn{3}{c}{PAMAP2} \\

\cmidrule(lr){3-5}
\cmidrule(lr){6-8}
\cmidrule(lr){9-11}

Exp. & Condition
& LR & SVM & MR
& LR & SVM & MR
& LR & SVM & MR \\

\midrule

E1 & Without magnetometer
& \regS & \regS & \regS
& -- & -- & --
& \regS & \regS & \regS \\

& Single sensor location
& -- & -- & --
& \regI & \regI & \regI
& \regI & \regI & \regI \\

\midrule

E2 & 12.5\,Hz
& \regS & \regS & \regT
& \regS & \regS & \regS
& \regS & \regS & \regT \\

& 3.125\,Hz
& \regT & \regT & \regI
& \regS & \regT & \regT
& \regS & \regS & \regT \\

\midrule

E3 & Low-pass at 6.25\,Hz
& \regS & \regS & \regS
& \regS & \regS & \regS
& \regS & \regS & \regS \\

& Low-pass at 1.5\,Hz
& \regT & \regS & \regT
& \regS & \regS & \regS
& \regS & \regT & \regS \\

\midrule

E4 & 10\,s windows
& \regS & \regS & \regS
& \regS & \regS & \regS
& \regS & \regS & \regS \\

& 2\,s windows
& \regI & \regI & \regI
& \regS & \regS & \regS
& \regT & \regT & \regT \\

& 1\,s windows
& \regI & \regI & \regI
& \regT & \regT & \regT
& \regI & \regI & \regI \\

\midrule

E5 & 6-bit quantization
& \regS & \regT & \regT
& \regS & \regS & \regS
& \regS & \regT & \regT \\

& 10\,dB SNR
& \regS & \regS & \regS
& \regT & \regS & \regS
& \regS & \regT & \regT \\

& 5\% packet loss
& \regS & \regS & \regS
& \regS & \regS & \regS
& \regS & \regS & \regS \\

\midrule

E6 & Mild-1
& \regS & \regS & \regS
& \regS & \regS & \regS
& \regS & \regS & \regS \\

& Mild-2
& \regS & \regS & \regS
& \regS & \regT & \regS
& \regS & \regS & \regS \\

& Mild-3
& \regS & \regS & \regS
& \regS & \regT & \regS
& \regS & \regS & \regS \\

& Conservative
& \regT & \regT & \regT
& \regI & \regI & \regI
& \regT & \regT & \regT \\

& Strong/aggressive
& \regI & \regI & \regI
& \regI & \regI & \regI
& \regI & \regI & \regI \\

& Extreme
& \regI & \regI & \regNA
& \regI & \regI & \regNA
& \regI & \regI & \regNA \\

\bottomrule
\end{tabular}

\par\medskip

\colorbox{sufficient}{\strut\textbf{S}: Sufficient}
\quad
\colorbox{transition}{\strut\textbf{T}: Transition}
\quad
\colorbox{insufficient}{\strut\textbf{I}: Insufficient}
\quad
\colorbox{unsupported}{\strut N/A: Unsupported}

\par\smallskip

\begin{minipage}{\textwidth}
\footnotesize
Sufficient: upper confidence bound $\leq 2$ pp.
Transition: lower confidence bound $\leq 2$ pp
and upper confidence bound $>2$ pp.
Insufficient: lower confidence bound $>2$ pp.
N/A indicates an unsupported MiniRocket input length.
Dashes indicate inapplicable or reference-equivalent
contrasts omitted from Table~\ref{tab:paired_loss}.
SVM denotes SVM-RBF and MR denotes MiniRocket.
\end{minipage}
\end{table}


\begin{table*}[t]
\centering
\caption{Dataset-specific configurations of the six E6 profiles.
The reference uses all input channels at the native sampling rate
with a 10-s window.}
\label{tab:e6_profiles}
\small
\setlength{\tabcolsep}{4pt}
\begin{tabular}{@{}lllrrrrrr@{}}
\toprule
Dataset & Profile & Channels retained
  & \shortstack{Rate\\(Hz)} & \shortstack{Window\\(s)}
  & \shortstack{Quant.\\(bits)} & \shortstack{Packet loss\\(\%)}
  & \shortstack{Low-pass\\(Hz)} & \shortstack{SNR\\(dB)} \\
\midrule
\multirow{6}{*}{DLA}
 & Mild-1       & All 9 wrist channels     & 50   & 10  & 12 & -- & -- & -- \\
 & Mild-2       & Wrist ACC and GYR       & 50   & 10  & 10 & -- & -- & -- \\
 & Mild-3       & Wrist ACC and GYR       & 25   & 10  & 10 & -- & -- & -- \\
 & Conservative & Wrist ACC and GYR       & 25   & 5   & 10 & -- & -- & -- \\
 & Strong       & Wrist ACC$_{x,y}$, GYR$_x$ & 12.5 & 2 & 8 & -- & -- & 30 \\
 & Extreme      & Wrist ACC$_{x,y}$, GYR$_x$ & 6.25 & 1 & -- & 5 & -- & 10 \\
\midrule
\multirow{6}{*}{MHealth}
 & Mild-1       & All 23 channels         & 25   & 10  & 12 & -- & -- & -- \\
 & Mild-2       & All 23 channels         & 25   & 7.5 & 10 & -- & -- & -- \\
 & Mild-3       & All 23 channels         & 25   & 5   & 10 & -- & -- & -- \\
 & Conservative & Forearm ACC and GYR     & 25   & 5   & 10 & -- & -- & -- \\
 & Strong       & Forearm ACC$_{x,y}$, GYR$_x$ & 12.5 & 2 & 8 & -- & -- & 30 \\
 & Extreme      & Forearm ACC$_{x,y}$, GYR$_x$ & 6.25 & 1 & 6 & 5 & -- & 10 \\
\midrule
\multirow{6}{*}{PAMAP2}
 & Mild-1       & All 27 channels         & 50   & 10  & 12 & -- & --  & -- \\
 & Mild-2       & ACC and GYR at all sites & 50  & 10  & 10 & 1  & --  & -- \\
 & Mild-3       & ACC and GYR at all sites & 25  & 10  & 8  & 5  & --  & -- \\
 & Conservative & ACC at all sites        & 25   & 5   & 8  & 5  & --  & -- \\
 & Strong       & ACC at all sites        & 12.5 & 2   & 6  & 5  & --  & -- \\
 & Extreme      & Ankle ACC               & 6.25 & 1   & 6  & 5  & 1.5 & -- \\
\bottomrule
\end{tabular}

\smallskip
\begin{minipage}{\textwidth}
\footnotesize
ACC and GYR denote accelerometer and gyroscope channels.
Dashes indicate inactive degradations.
Low-pass denotes filtering beyond the anti-aliasing used for decimation.
SNR is the signal-to-noise ratio of the injected Gaussian noise.
\end{minipage}
\end{table*}

\end{document}